\documentclass[letterpaper, 10 pt, conference]{ieeeconf}
\IEEEoverridecommandlockouts                              %

\usepackage[noadjust]{cite}

\usepackage{graphicx}
\usepackage{amsmath} %
\usepackage{amssymb}  %
\usepackage{multirow}
\usepackage{balance}
\usepackage[T1]{fontenc}
\usepackage{tikz}

\usepackage[hidelinks]{hyperref}
\hypersetup{
  pdftitle={Sampling-based Model Predictive Control over Latent World Models for Interaction-Aware Planning},
  pdfauthor={Andrei-Carlo Papuc, Diego Martinez-Baselga, Javier Alonso-Mora}
}
\usepackage[bottom]{footmisc} %

\newtheorem{problem}{Problem}

\usepackage[ruled, linesnumbered, vlined]{algorithm2e}
\SetAlFnt{\small}
\SetAlCapFnt{\small}
\SetAlCapNameFnt{\small}

\usepackage{upgreek}
\usepackage{bm}

\definecolor{colorfor1}{HTML}{6da4f3}
\definecolor{colorfor2}{HTML}{8ec18b}
\definecolor{colorfor3}{HTML}{ea6e68}

\definecolor{significant_001}{HTML}{68c79c}
\definecolor{significant_01}{HTML}{4f9a90}
\definecolor{significant_05}{HTML}{fa8c63}

\title{\LARGE \bf Sampling-based Model Predictive Control over Latent World Models for Interaction-Aware Planning}

\author{Andrei-Carlo Papuc$^{*,1}$, Diego Martinez-Baselga$^{*,1,2}$, and Javier Alonso-Mora$^{1}$%
\thanks{This work was supported by the Office of Naval Research Global under Grant N62909-25-12027 (Project SECURE).
        Views and opinions expressed are, however, those of the author(s) only and do not necessarily reflect those of the granting authority.}%
\thanks{*Equal contribution.}%
\thanks{$^{1}$The authors are with the Cognitive Robotics Department, Delft University of Technology, Delft, The Netherlands
        {\tt\small \{a.c.papuc, j.alonsomora\}@tudelft.nl}}%
\thanks{$^{2}$The authors are with RoPeRt Group, DIIS-I3A, University of Zaragoza, 50018, Zaragoza, Spain.
        {\tt\small \{diegomartinez\}@unizar.es}}%
\thanks{This work has been submitted to the IEEE for possible publication. Copyright may be transferred without notice, after which this version may no longer be accessible.}%
}

\begin{document}

\maketitle
\thispagestyle{empty}
\pagestyle{empty}

\begin{abstract}
Robots operating in interactive environments must anticipate how their actions affect both their own state and the surrounding world. We address this challenge with a motion-planning framework that combines an offline-trained world model, which decouples learning interaction dynamics from specifying downstream tasks, with sampling-based model predictive control, also refered to as Model Predictive Path Integral Control (MPPI). A history- and action-conditioned predictor generates autoregressive rollouts in latent space, while a jointly trained decoder recovers the physical state variables required for task-cost evaluation. MPPI uses these predictions to optimize actions in a receding-horizon loop, enabling task objectives to be changed without retraining the dynamics model.
We evaluate the approach with a simulated mobile manipulator interacting with a box. Training uses interaction data recorded from an expert that reaches goal positions with the end effector producing
incidental box motion, rather than demonstrations
tailored to every downstream objective. Then, the framework is evaluated on reaching, reaching with base and box
clearance, and box pushing tasks. The proposed method achieves higher observed success
than IQL and TD3+BC offline reinforcement learning baselines with the
same encoder architecture and observation history, demonstrating its higher effectiveness even in tasks that are different from the ones of the expert in the dataset recording.
\end{abstract}

\section{Introduction}\label{sec:introduction}

Robot operation requires reasoning about both robot motion and the
changes that motion can induce in the environment. A movable object may
obstruct robot motion, require clearance from the mobile base, or
be the object that the robot must deliberately push toward a target.
These objectives call for different interactions with the same physical
scene. Predicting only the robot's kinematics does not describe how
contact changes object poses, and a controller should also anticipate the
consequences of its actions for the surrounding world.

Imitation learning addresses robot control by learning from demonstrations
of desired behavior~\cite{osa2018imitation}. In task-specific settings,
this requires demonstrations covering the objective and situations the
robot must handle, making changes in the desired interaction dependent
on the available demonstration coverage. Conventional online deep
reinforcement learning (DRL) instead improves a policy through active
interaction with the environment, but collecting this experience can be
costly in robotic systems~\cite{haarnoja2018sac}. These considerations
motivate a different use of recorded experience: learning how actions
change the environment, then specifying what the robot should achieve
through a planning cost rather than demonstrations of each desired behavior
or a new round of online policy learning.

\begin{figure}[!t]
  \centering
  \includegraphics{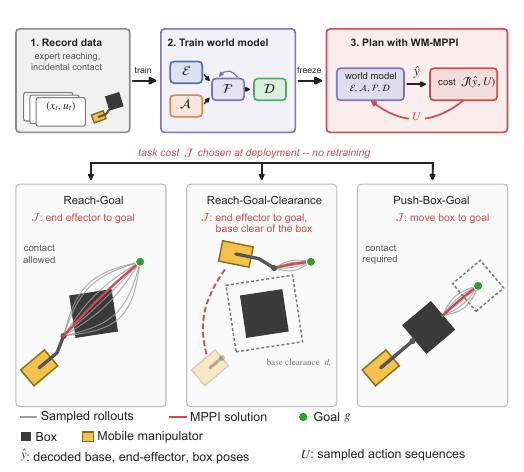}
  \caption{Overview of WM-MPPI. A world model learned from offline reaching trajectories with incidental object contact is reused for reaching, reaching with base–box clearance, and box pushing. Task objectives are specified through planning costs at deployment, without retraining the world model.}
  \label{fig:teaser}
\end{figure}

Action-conditioned world models~\cite{zhou2025dino,assran2025vjepa2}
provide a basis for this separation
between prediction and task specification. Predicted consequences of
candidate actions can be evaluated against a chosen objective at planning
time. Predicting in latent space further separates the representation
used to model dynamics from the state variables needed to define a task reward or cost function.

In this work, we learn a latent world model for mobile manipulation
from offline interactions collected by a kinematic controller, using
measured robot configurations and object poses.
As illustrated in Fig.~\ref{fig:teaser}, WM-MPPI reuses the same learned dynamics for reaching, reaching with clearance, and box pushing by changing the planning cost.
We evaluate the method in a simulated mobile manipulator interacting with a box, in tasks that are different from the ones used to record training data.
The approach outperforms two offline RL baselines across these tasks,
demonstrating that the learned dynamics support planning for partially
unseen objectives without task-specific retraining. The main contributions are:
\begin{itemize}
 \item An offline-trained, history-conditioned world model of
 robot-environment interaction, combining multistep latent prediction and
 joint decoding of task-relevant state variables.
 \item Its integration with MPPI to reuse the learned dynamics across
 physical task costs, without task-specific dynamics retraining or
 decoding and re-encoding intermediate latent predictions.
 \item A three-task mobile-manipulation evaluation framework comparing
 learned-model planning with two offline RL baselines under comparable
 observation and training settings, proving the performance of the method.
\end{itemize}

\section{Related Work}\label{sec:related}

\subsection{Motion planning and interaction-aware control}
MPPI evaluates candidate control sequences in
parallel~\cite{williams2017mppi}, with ancillary controllers informing
the sampling distribution~\cite{trevisan2024biased}.
GPU-parallel joint-space MPC enables reactive
manipulation~\cite{bhardwaj2022storm}, while whole-body MPC couples
base, arm, and manipulated-object dynamics~\cite{sleiman2021unified}.
Navigation among movable obstacles similarly exploits object
displacement to enable robot motion~\cite{stilman2005navigation}.

Simulator-based predictive control supports contact-rich
behaviors~\cite{howell2022predictive,jiang2024dexsim2real}, but depends
on accurate interaction models. Dynamics
randomization~\cite{peng2018simtoreal} and interaction-based model
identification~\cite{jiang2024dexsim2real} address this dependence.
Our approach instead learns interaction dynamics from recorded
transitions while retaining explicit task costs for planning.

\subsection{Policy learning for robotics}
Imitation learning acquires behavior from
demonstrations~\cite{osa2018imitation,fu2025mobilealoha}.
Diffusion and generalist policies support diverse behaviors and
conditioning~\cite{chi2023diffusion,ha2025umilegs,ghosh2024octo},
although their coverage depends on the demonstrations and adaptation
procedure. Reinforcement learning acquires whole-body mobile
manipulation policies through environment interaction and
task rewards~\cite{kindle2020wholebody,fu2023wholebody}.

Offline RL instead learns from fixed datasets without additional
environment interaction during training. IQL combines expectile
value learning with advantage-weighted policy
extraction~\cite{kostrikov2021iql}, whereas TD3+BC regularizes actor
updates toward recorded actions~\cite{fujimoto2021minimalist}.
Our approach learns action-conditioned dynamics rather than a policy,
allowing downstream objectives to change through planning costs
without dynamics retraining, provided the data cover the required
interactions.

\subsection{World models for planning and policy learning}
Learned dynamics support trajectory optimization and policy learning
from predicted experience. Dynamics ensembles enable trajectory
sampling for control~\cite{chua2018pets}, and recurrent latent models
support planning from images~\cite{hafner2019planet}. Imagined latent
trajectories can instead train policies~\cite{hafner2020dreamer},
including on physical robots~\cite{wu2023daydreamer}. Other methods
combine short-horizon latent planning with learned terminal
values~\cite{hansen2022tdmpc,hansen2024tdmpc2}.
Our controller evaluates predicted trajectories using externally
specified physical costs, without learning a reward or terminal value.

World models differ in their predicted
representations~\cite{ai2025review}, including future images for
visual-goal planning~\cite{ebert2018foresight,zhou2024robodreamer}.
We instead use measured robot configurations and object poses,
avoiding scene reconstruction. Temporal context helps address partial
observability in interaction
models~\cite{li2019propagation,ai2024robopack}. Our model uses state
histories to propagate latent dynamics and decodes the physical
quantities needed for cost evaluation.

DINO-WM predicts pretrained visual features for offline model learning
and image-goal planning~\cite{zhou2025dino}, while V-JEPA 2 adapts video
representations to action-conditioned robot prediction and
planning~\cite{assran2025vjepa2}. LeWorldModel learns latent dynamics
end-to-end with Gaussian regularization~\cite{maes2026leworldmodel},
building on LeJEPA's SIGReg objective~\cite{balestriero2025lejepa}.
We adopt this training principle for measured state histories and
multistep autoregressive supervision. A jointly trained decoder
recovers selected physical quantities, connecting latent rollouts to
explicit interaction costs without reconstructing the complete
encoder input.

\section{Problem Formulation}\label{sec:problem}

We consider a robot interacting with an environment with discrete time dynamics. Let $\boldsymbol{x}_t \in \mathbb{X} \subseteq \mathbb{R}^{N_x}$ denote the joint state of the robot and the environment at time step $t$, which includes the poses of the robot and the surrounding objects. Let $\boldsymbol{u}_t \in \mathbb{U} \subseteq \mathbb{R}^{N_u}$ denote the control input applied to the robot. The coupled robot-environment evolution is governed by unknown dynamics
\begin{equation}
\boldsymbol{x}_{t+1}
=
\mathcal{G}(\boldsymbol{x}_t,\boldsymbol{u}_t),
\label{eq:dynamics}
\end{equation}
where $\mathcal{G}$ captures both the robot dynamics and the changes induced in the environment through interaction. We assume that $\mathcal{G}$ is not known explicitly.

Instead, we have access to a dataset $\mathcal{S}$ of trajectories collected from previous interactions between the robot and the environment,
\begin{equation}
\mathcal{S}
=
\left\{
(\boldsymbol{x}_t,\boldsymbol{u}_t)
\right\}_{t=1}^{N}
\end{equation}
The dataset therefore provides observations of the coupled system evolution under different control inputs.

The desired behavior is specified through a stage cost ($\mathcal{J}:\mathbb{X}\times\mathbb{U}\rightarrow\mathbb{R}$), which evaluates the joint robot-environment state and the applied control. This cost can encode objectives such as reaching a target robot pose or moving an object to a desired position. The objective is to determine a control sequence that minimizes the accumulated cost until episode termination. The problem is defined as
\begin{problem}
\label{prob:control}
Given the current joint state $\boldsymbol{x}_t$ and the interaction dataset $\mathcal{S}$, find the control sequence that satisfies
\begin{subequations}\label{prob:synthesis}
\begin{align}
\underset{\boldsymbol{x}_t\in\mathbb{X}, \boldsymbol{u}_t\in\mathbb{U}}{\arg\min}\quad &\sum_{t=0}^M\mathcal{J}(\boldsymbol{x}_t, \boldsymbol{u}_t)
  \label{eq:prob1}\\
\text{s.t. }\quad 
 &\boldsymbol{x}_{0} = \boldsymbol{x}_{init},\\
  & \boldsymbol{x}_{t+1}=\widehat{\mathcal{G}}_\mathcal{S}(\boldsymbol{x}_t, \boldsymbol{u}_t), 
\end{align}
\end{subequations}
where $\boldsymbol{x}_{init}$ denotes the initial joint state and $M$ the steps until episode termination. Since $\mathcal{G}$ in \eqref{eq:dynamics} is unknown, solving this problem requires learning a model of the coupled robot-environment dynamics from the available interaction data, denoted as $\widehat{\mathcal{G}}_\mathcal{S}$.
\end{problem}

\section{Approach}\label{sec:approach}

\begin{figure*}[!t]
  \centering
  \includegraphics{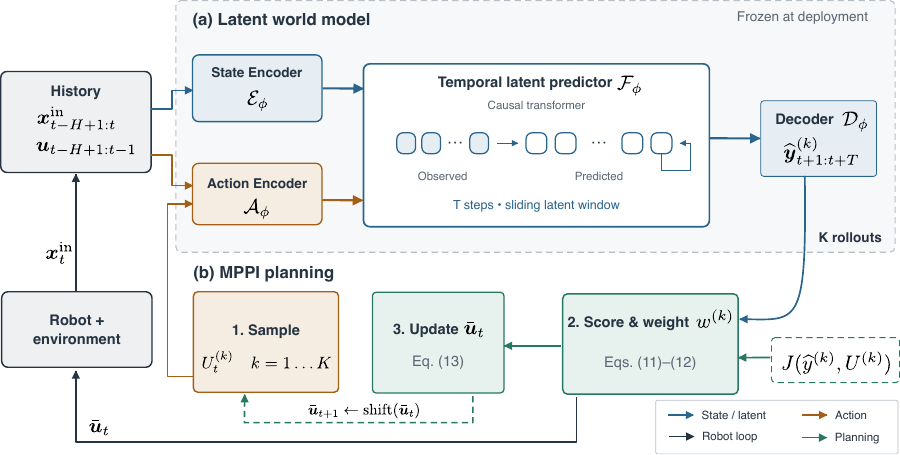}
  \caption{WM-MPPI architecture and control loop. (a) State and action encoders condition a causal transformer that predicts future latent states autoregressively; a decoder maps these predictions to physical quantities for cost evaluation. (b) MPPI scores sampled action sequences, updates the nominal sequence, and executes its first action before replanning. World-model parameters remain frozen during deployment.}
  \label{fig:methodology}
\end{figure*}

To approximate the unknown dynamics \(G\) from the interaction dataset \(\mathcal{S}\), we jointly train a state encoder, an action encoder, a temporal latent predictor, and a physical-state decoder. At deployment, MPPI uses the frozen model to evaluate candidate action sequences under task-specific costs (c.f Fig.~\ref{fig:methodology}).

\subsection{World model}\label{sec:wm}

The world model components are an observation
encoder $\mathcal{E}_\theta$, an action encoder
$\mathcal{A}_\theta$, a temporal latent predictor $\mathcal{F}_\theta$, and a decoder $\mathcal{D}_\phi$.
Here $\mathcal{F}_\theta$ denotes the learned latent predictor, whereas
$\mathcal G$ denotes the unknown physical dynamics. All components are
trained jointly, without requiring an explicit model of the interactions. They are described in the following.

\subsubsection{State encoding and latent history}
\label{sec:encoder}
We retain $\boldsymbol x_t\in\mathbb X$ for the joint state defined in
Section~\ref{sec:problem}. Let $\boldsymbol x_t^{\rm in}$ denote the components of this state that can be measured, supplied to the encoder. Although~\eqref{eq:dynamics} describes evolution
in the joint state space, the predictor uses a history of measurements to
encode temporal information that may not be available from measurements, such as the velocity or acceleration of objects in the environment. Given a time horizon of H, the shared encoder
produces the frame embedding of ${\boldsymbol x}_i,\; \forall {\boldsymbol x}_i \in {\boldsymbol x}_{t-H+1},\dots {\boldsymbol x}_t$ as
\begin{equation}
 \boldsymbol z_i
 =\mathcal{E}_\theta({\boldsymbol x}_i)\in\mathbb R^Z.
 \label{eq:history-encoding}
\end{equation}
Here $Z$ is the latent dimension. The latent context stacks the $H$ frame
embeddings into an $H\times Z$ matrix, rather than concatenating the raw
history into a single encoder input. The observation encoder $\mathcal{E}_\theta$
is a multilayer perceptron.

\subsubsection{Action conditioning and latent dynamics}
The control input $\boldsymbol u_i$ is applied at time $i$ and produces
the transition to time $i+1$, consistently with~\eqref{eq:dynamics}.
The action encoder $\mathcal{A}_\theta$ uses a multilayer perceptron to map this input to a conditioning vector,
\begin{equation}
 \boldsymbol a_i=\mathcal{A}_\theta(\boldsymbol u_i).
 \label{eq:action-encoder}
\end{equation}
The temporal predictor $\mathcal{F}_\theta$ adds learned positional embeddings to
the latent sequence and processes it with a transformer using causal
self-attention and feed-forward layers with GELU activations. Action embeddings
condition the frame tokens through adaptive layer normalization, providing
action-dependent shifts, scales, and residual gates rather than additional
attention tokens. Causal masking prevents each token from attending to
later frames. A final normalization and the independent prediction
projector map the transformer outputs to predicted embeddings.

Future embeddings are generated autoregressively over $T$ prediction
steps. Initially, $\widehat{\boldsymbol z}_i=\boldsymbol z_i$ for the
observed context $i=t-H+1,\ldots,t$. For $j=0,\ldots,T-1$, the next
embedding is
\begin{equation}
 \widehat{\boldsymbol z}_{t+j+1}=
 \left[\mathcal{F}_\theta\!\left(
 \widehat{\boldsymbol z}_{t+j-H+1:t+j},
 \boldsymbol a_{t+j-H+1:t+j}
 \right)\right]_H,
 \label{eq:latent-rollout}
\end{equation}
where $[\cdot]_H$ selects the last output token and the conditioning
sequence contains the corresponding action embeddings. After each
prediction, the oldest embedding is discarded and the new one is appended.
Thus the first prediction pairs frames $t-H+1,\ldots,t$ with their
outgoing actions $\boldsymbol u_{t-H+1},\ldots,\boldsymbol u_t$.
Subsequent predictions use the supplied future controls. The same
sliding-window recursion is used during training and inference, without
decoding and re-encoding predicted states between steps.

\subsubsection{Decoder and task-relevant output state}\label{sec:decoder}
To relate latent predictions to the task cost $\mathcal J$, the decoder
recovers a vector $\boldsymbol y_i$ of selected physical quantities from
the joint state $\boldsymbol x_i$. The decoded output need not have the
same dimension, components, or representation as the encoder input
$\boldsymbol x_i^{\rm in}$. Its role is to recover the quantities required
by the cost function used in planning, not necessarily to reconstruct the entire joint state.

The decoder $\mathcal{D}_\phi$ consists of a multi layer perceptron network. 
\begin{equation}
 \widehat{\boldsymbol y}_i
 = \mathcal{D}_\phi(\widehat{\boldsymbol{z}}_i),
 \label{eq:decoder}
\end{equation}
where $\odot$ denotes elementwise multiplication.
Applying~\eqref{eq:decoder} to $\widehat{\boldsymbol z}_{t+j}$ provides
the corresponding future physical prediction. Fields not included in
$\boldsymbol y$ are not treated as learned predictions. This separates
the latent dynamics representation from the physical representation used
to evaluate task objectives.

\subsubsection{Training losses}\label{sec:loss}
We follow the latent prediction and SIGReg training objective of \cite{maes2026leworldmodel}. Unlike its teacher-forced next-embedding loss, we
supervise the autoregressive rollout in~\eqref{eq:latent-rollout} over
$T$ future steps. For $B$ trajectory windows, each with $H$ context
frames, our prediction loss is
\begin{equation}
 \mathcal L_{\rm pred}=\frac{1}{BTD}
 \sum_{b=1}^{B}\sum_{j=1}^{T}
 \|\widehat{\boldsymbol z}_{b,t+j}-\boldsymbol z_{b,t+j}\|_2^2.
 \label{eq:prediction-loss}
\end{equation}
Here $\boldsymbol z_{b,t+j}$ is the encoded recorded input and
$\widehat{\boldsymbol z}_{b,t+j}$ its rollout prediction; the loss is
averaged over the batch, future steps, and latent dimensions. As in \cite{maes2026leworldmodel}, gradients also pass through the target embeddings.
We denote by $\mathcal L_{\rm SIG}$ the SIGReg penalty, applied across
the batch separately at each of the $H+T$ encoded context and future
frames. 

In addition to these latent-space terms, we jointly supervise the decoder
on physical targets $\boldsymbol y_i$, using a quadratic loss $\mathcal L_{\rm dec}$. The complete
objective is
\begin{equation}
 {\mathcal L=\mathcal L_{\rm pred}
 +\lambda_{\rm SIG}\mathcal L_{\rm SIG}+\lambda_{\rm dec}\mathcal L_{\rm dec}.}
 \label{eq:total-loss}
\end{equation}
where $\lambda_{\rm SIG}=0.09$ and $\lambda_{\rm dec}=1.0$. All world-model components are optimized jointly.

\subsection{Planning with MPPI}\label{sec:mppi}

We use model predictive path integral (MPPI) control to approximately solve
Problem~\ref{prob:control} using the learned world model. At each planning
call, the controller samples input sequences, scores their predicted
outcomes, and combines them into an updated nominal sequence. This
procedure is applied in a receding-horizon fashion: only the first input
is executed before replanning from new measurements.

\subsubsection{Control problem with learned rollouts}
At time $t$, the controller uses a history of $H$ measured frames to
predict the effects of candidate controls over a horizon of $T$ steps.
The corresponding optimization problem is
\begin{subequations}
\begin{align}
 \underset{\boldsymbol{x}_i\in\mathbb{X},\,\boldsymbol{u}_i\in\mathbb{U}}{\arg\min} &
 \quad\mathcal J(\boldsymbol x_t,\boldsymbol u_t)+\sum_{i=t+1}^{t+T}\mathcal J(\widehat{\boldsymbol y}_i,\boldsymbol u_i)
 \label{eq:mpc-running-cost}\\
 \text{s.t.}\quad &\boldsymbol z_i=\mathcal{E}_\theta(\boldsymbol x_i),\label{eq:z_e}\\
 &\boldsymbol a_i=\mathcal{A}_\theta(\boldsymbol u_i),\\
 &\widehat{\boldsymbol z}_{t+j+1}=\left[\mathcal{F}_\theta\!\left(
 \widehat{\boldsymbol z}_{t+j-H+1:t+j},\right.\right.\label{eq:z_f}\\
 &\left.\left.\hphantom{\widehat{\boldsymbol z}_{t+j+1}=}\boldsymbol a_{t+j-H+1:t+j}
 \right)\right]_H,\nonumber\\
 &\widehat{\boldsymbol y}_{t+j+1}
 =\mathcal{D}_\phi(\widehat{\boldsymbol z}_{t+j+1}).
\end{align}
\end{subequations}
where the encoding constraint~\eqref{eq:z_e} applies to
$i\in\{t-H+1,\ldots,t\}$ and the prediction constraint~\eqref{eq:z_f}
to $j\in\{0,\ldots,T-1\}$. All candidates share the same encoded
history and past controls; only their proposed future inputs differ.
The action encoder $\mathcal{A}_\theta$ supplies the conditioning vectors used by
$\mathcal{F}_\theta$ to generate each latent rollout, as described in
\eqref{eq:latent-rollout}.

The decoder $\mathcal{D}_\phi$ maps the predicted embeddings to the physical
trajectory $\widehat{\boldsymbol y}_{t+1:t+T}$ used to evaluate the
objective in~\eqref{eq:mpc-running-cost}. Task parameters remain fixed
throughout a planning call and may be refreshed when new measurements
become available.

\subsubsection{Cost weighting and receding-horizon execution}
At refinement iteration $r$, MPPI~\cite{williams2017mppi} forms $K$ candidate sequences
$\boldsymbol U_t^{(k,r)}$ around the nominal sequence
$\bar{\boldsymbol U}_t^{(r)}=
(\bar{\boldsymbol u}_t^{(r)},\ldots,\bar{\boldsymbol u}_{t+T-1}^{(r)})$,
the current estimate of the future control sequence, with $k=1,\ldots,K$
indexing candidates. Perturbations use
Halton sequences~\cite{halton1960efficiency}, transformed to Gaussian
samples and linearly interpolated across time.

The rollout costs $\mathcal J_k^{(r)}$ from~\eqref{eq:mpc-running-cost}
determine the normalized weights and nominal update:
\begin{align}
 \rho^{(r)}&=\min_k\mathcal J_k^{(r)},\\
 w_k^{(r)}&=
 \frac{\exp[-(\mathcal J_k^{(r)}-\rho^{(r)})/\lambda]}
 {\sum_{i=1}^K\exp[-(\mathcal J_i^{(r)}-\rho^{(r)})/\lambda]},
 \label{eq:weights}\\
 \bar{\boldsymbol U}_t^{(r+1)}
 &=\sum_{k=1}^K w_k^{(r)}\boldsymbol U_t^{(k,r)}.
 \label{eq:mppi-update}
\end{align}
Here $\lambda>0$ controls the preference for lower-cost candidates, and
subtracting $\rho^{(r)}$ improves numerical stability. We use rollout-cost-only and
biased weighting \cite{trevisan2024biased}, with a sequence of no input actions as ancilliary controller.

The first input of the optimized trajectory is executed
and new measurements update the latent history. The next call is
warm-started by shifting the sequence and repeating its final input;
for longer action knots, shifting occurs only at knot boundaries.

\section{Experimental Setup}\label{sec:setup}

\subsection{Robot, environment, and state and action spaces}
We consider a mobile manipulator with a planar base and six
joints arm interacting with a free $2\,\mathrm{kg}$ box, simulated in mjlab~\cite{zakka2026mjlablightweightframeworkgpuaccelerated}. The box measures
$0.7\times0.7\times0.5\,\mathrm m$ and is initially centered at
$(0.5,0,0.25)\,\mathrm m$.

The encoder input contains the base pose
$\boldsymbol b_t=(x_{b,t},y_{b,t},\psi_{b,t})^\top$ and velocity
$\boldsymbol v_{b,t}=(v_{x,t}^w,v_{y,t}^w,\dot\psi_{b,t})^\top$,
joint positions $\boldsymbol q_t$ and velocities $\dot{\boldsymbol q}_t$,
and end-effector and box poses $(\boldsymbol p_{e,t},\boldsymbol Q_{e,t})$
and $(\boldsymbol p_{o,t},\boldsymbol Q_{o,t})$, using scalar-first unit quaternions.
Together, these form the 32-dimensional input:
\begin{equation}
 \begin{split}
 \boldsymbol x_t^{\rm in}=\{\boldsymbol b_t,\boldsymbol q_t,
 \boldsymbol v_{b,t},\dot{\boldsymbol q}_t,
 \boldsymbol p_{e,t},\boldsymbol Q_{e,t},\boldsymbol p_{o,t},\boldsymbol Q_{o,t}\}.
 \end{split}
 \label{eq:features}
\end{equation}
The decoder outputs only the base, end-effector, and box poses, giving
15 coordinates with rotation vectors
$\boldsymbol r_{e,t}=\operatorname{Log}(\boldsymbol Q_{e,t})$ and
$\boldsymbol r_{o,t}=\operatorname{Log}(\boldsymbol Q_{o,t})$:
\begin{equation}
 \boldsymbol y_t=\{\boldsymbol b_t,\boldsymbol p_{e,t},
 \boldsymbol r_{e,t},\boldsymbol p_{o,t},\boldsymbol r_{o,t}\}\in\mathbb R^{15}.
 \label{eq:decoded-fields}
\end{equation}

The normalized action $\boldsymbol u_t\in\mathbb U=[-1,1]^9$ combines
body-frame base velocities and six relative joint targets:
\begin{align}
 \boldsymbol u_t&=(u_{t,x},u_{t,y},u_{t,\psi},\boldsymbol u_{t,q}^\top)^\top,
 \label{eq:action}\\
 (v_{x,t}^{\rm body},v_{y,t}^{\rm body},\omega_{z,t})
 &=(0.5u_{t,x},0.5u_{t,y},u_{t,\psi}),\label{eq:base-command}\\
 \boldsymbol q_t^{\rm cmd}&=\boldsymbol q_t+0.05\boldsymbol u_{t,q}.
 \label{eq:joint-command}
\end{align}
Here $\boldsymbol u_{t,q}\in\mathbb R^6$ contains the joint-action components.
Linear and angular velocities are in $\mathrm{m/s}$ and $\mathrm{rad/s}$,
and joint offsets are in radians. Joint targets are recomputed from
measured positions at the internal control rate. With a control interval
of $0.1\,\mathrm s$, we use $T=4$ prediction steps and $H=5$ context
frames, covering a $0.4\,\mathrm s$ horizon and lookback, respectively.

\subsection{Dataset and generation procedure}\label{sec:dataset}
The interaction dataset $\mathcal D$ is generated with a kinematic MPPI
controller with ground truth robot dynamics that drives the end effector toward a target. We use three collection tasks with different target distributions:
\begin{itemize}
 \item \texttt{Far-Goal}: a fixed world-frame target outside the box
 footprint, sampled at a horizontal distance of $1.5$--$2.0\,\mathrm m$
 from the initial box center.
 \item \texttt{Volume-Goal}: a fixed world-frame target sampled in an
 expanded volume that includes the box interior and surrounding space.
 \item \texttt{Relative-Goal}: a target sampled inside the box and kept
 fixed relative to it, so the target moves as the box moves.
\end{itemize}
These tasks yield a dataset of scenarios with and without box motion,
as the planner does not optimize box behavior but the target definitions
force interaction with it in some scenarios.

The three recorded datasets contain 5056 episodes each, collected using
64 parallel environments with success termination disabled. Each episode
lasts $5\,\mathrm s$, yielding 15,168 episodes and about 21 hours of
combined experience equally distributed among the tasks.

\subsection{Evaluation tasks and comparison methods}\label{sec:tasks}
We evaluate our method on three tasks with the same robot and action
space, randomized initial
base poses, and episodes of up to $10\,\mathrm s$. Evaluation goals
$\boldsymbol g$ remain fixed in world coordinates.

\subsubsection{\texttt{Reach-Goal}}
In this task, the goal is sampled relative to the
initial box pose from a volume extending approximately $0.5\,\mathrm m$
beyond each horizontal side and $0.5\,\mathrm m$ above the box, then
transformed into world coordinates. Success requires
\begin{equation}
 \|\boldsymbol p_{e,t}-\boldsymbol g\|_2<0.06\,\mathrm m.
 \label{eq:reach-success}
\end{equation}
Contact and box motion are not penalized.

\subsubsection{\texttt{Reach-Goal-Clearance}}\label{sec:collision}
This task adds base clearance
to the same reaching objective, to force the robot to keep the base away from the box. The indicator $\mathcal C(A_t,B_t)$ uses
a separating-axis test on oriented base and box footprints,
with margin $d_c=0.05\,\mathrm m$. Success requires
\begin{equation}
 \|\boldsymbol p_{e,t}-\boldsymbol g\|_2<0.06\,\mathrm m
 \quad\land\quad\mathcal C(A_t,B_t)=0.
 \label{eq:clearance-success}
\end{equation}
A clearance violation terminates the episode as a failure, even if the
end effector is within the goal tolerance.

\subsubsection{\texttt{Push-Box}}
The target is placed $0.5\,\mathrm m$
beyond the initial box center, at the same height and in the direction
away from the initial base position, with an angular deviation sampled
uniformly within $\pm30^\circ$. Success depends on the box, not the end
effector:
\begin{equation}
 \|\boldsymbol p_{o,t}-\boldsymbol g\|_2<0.06\,\mathrm m.
 \label{eq:push-success}
\end{equation}
The robot must establish contact and transport the box toward the goal.

\subsection{Baselines, training, and objectives}\label{sec:baseline}
\label{sec:implementation}
  We compare our approach, denoted as WM-MPPI against IQL~\cite{kostrikov2021iql}
  and TD3+BC~\cite{fujimoto2021minimalist}, using the implementations
  provided by d3rlpy~\cite{d3rlpy}. Both offline RL baselines use the
  world model's per-frame encoder and projector architecture and the same
  $H=5$ observation history, corresponding to $0.4\,\mathrm{s}$ at a
  control interval of $\delta=0.1\,\mathrm{s}$. The five frame embeddings
  are concatenated with the task goal. All offline RL network parameters
  are initialized and trained independently from scratch; weights are not
  transferred from the trained world model.

For offline RL, four hindsight-relabeled copies \cite{andrychowicz2017her} are produced in memory
  for every recorded episode. Each copy uses one future achieved position
  as a fixed goal: a future end-effector position for the reaching tasks
  and a future box position for pushing. A relabeled episode terminates at
  its first success. All copies derived from one source episode remain in
  the same training or validation partition. During evaluation, the
  policies receive the actual goal sampled by the environment.

Offline RL rewards are computed from measured successor states, whereas
  world-model MPPI evaluates states predicted and decoded from the learned
  latent dynamics. With planning horizon $T=4$ and action weight $w_u=0.001$, the reaching
  reward is
\begin{equation}
 r_t=-\left(\|\boldsymbol p_{e,t+1}-\boldsymbol g\|_2^2
 +w_u T\delta\|\boldsymbol u_t\|_2^2\right).
 \label{eq:reach-reward}
\end{equation}
Reaching with clearance applies an additional penalty at every
  transition whose successor state violates the base-box clearance
  condition:
\begin{equation}
 \begin{split}
 r_t=-\bigl(&\|\boldsymbol p_{e,t+1}-\boldsymbol g\|_2^2
 +w_u T\delta\|\boldsymbol u_t\|_2^2\\
 &+100\mathcal C(A_{t+1},B_{t+1})\bigr).
 \end{split}
 \label{eq:clearance-reward}
\end{equation}
For box pushing,
\begin{equation}
 \begin{split}
 r_t=-\bigl(&0.1\|\boldsymbol p_{e,t+1}-\boldsymbol p_{o,t+1}\|_2^2\\
 &+10\|\boldsymbol p_{o,t+1}-\boldsymbol g\|_2^2
 +w_u T\delta\|\boldsymbol u_t\|_2^2\bigr),
 \end{split}
 \label{eq:push-reward}
\end{equation}
where the first term encourages the robot to start box contact.

MPPI evaluates predicted trajectories using the same task-distance
  penalties as the offline-RL rewards, denoting the distance term as by $\ell(\boldsymbol y,\boldsymbol g)$:
\begin{equation}
 \begin{split}
 \mathcal J(\boldsymbol U_t)={}&\frac1T\sum_{j=1}^{T}
 \ell(\widehat{\boldsymbol y}_{t+j},\boldsymbol g)+w_u\delta\sum_{j=0}^{T-1}\|\boldsymbol u_{t+j}\|_2^2\\
 &+w_c\max_{j=1,\ldots,T}\mathcal C(\widehat A_{t+j},\widehat B_{t+j}),
 \end{split}
 \label{eq:task-mppi-cost}
\end{equation}
where $w_c=100$ for clearance and zero otherwise.

\section{Experiments}\label{sec:experiments}

\begin{figure*}[ht]
 \centering
 \begin{tabular}{@{}c@{\hspace{0.02\textwidth}}c@{\hspace{0.02\textwidth}}c@{}}
     \includegraphics[width=0.32\textwidth]{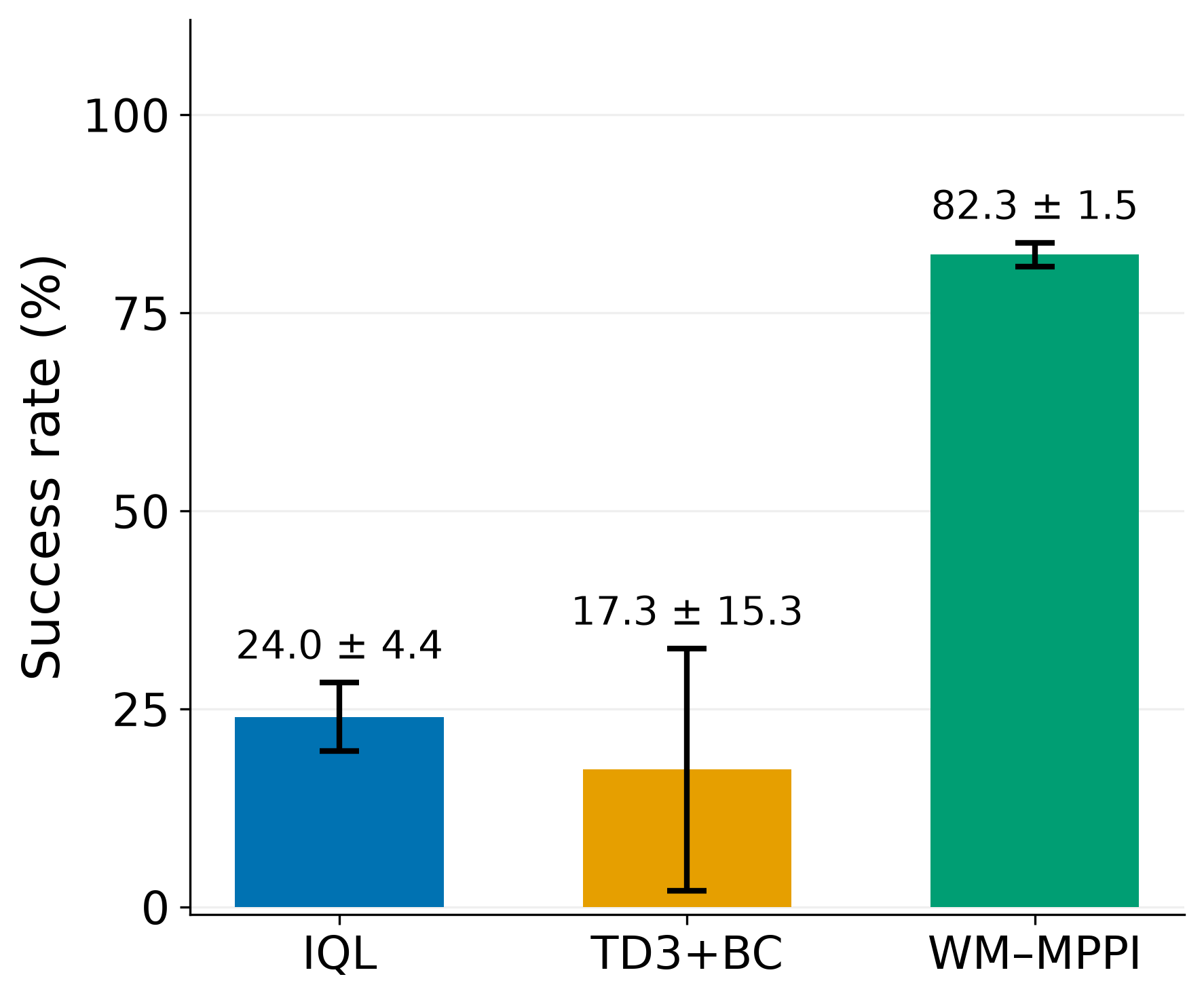} &
 \includegraphics[width=0.32\textwidth]{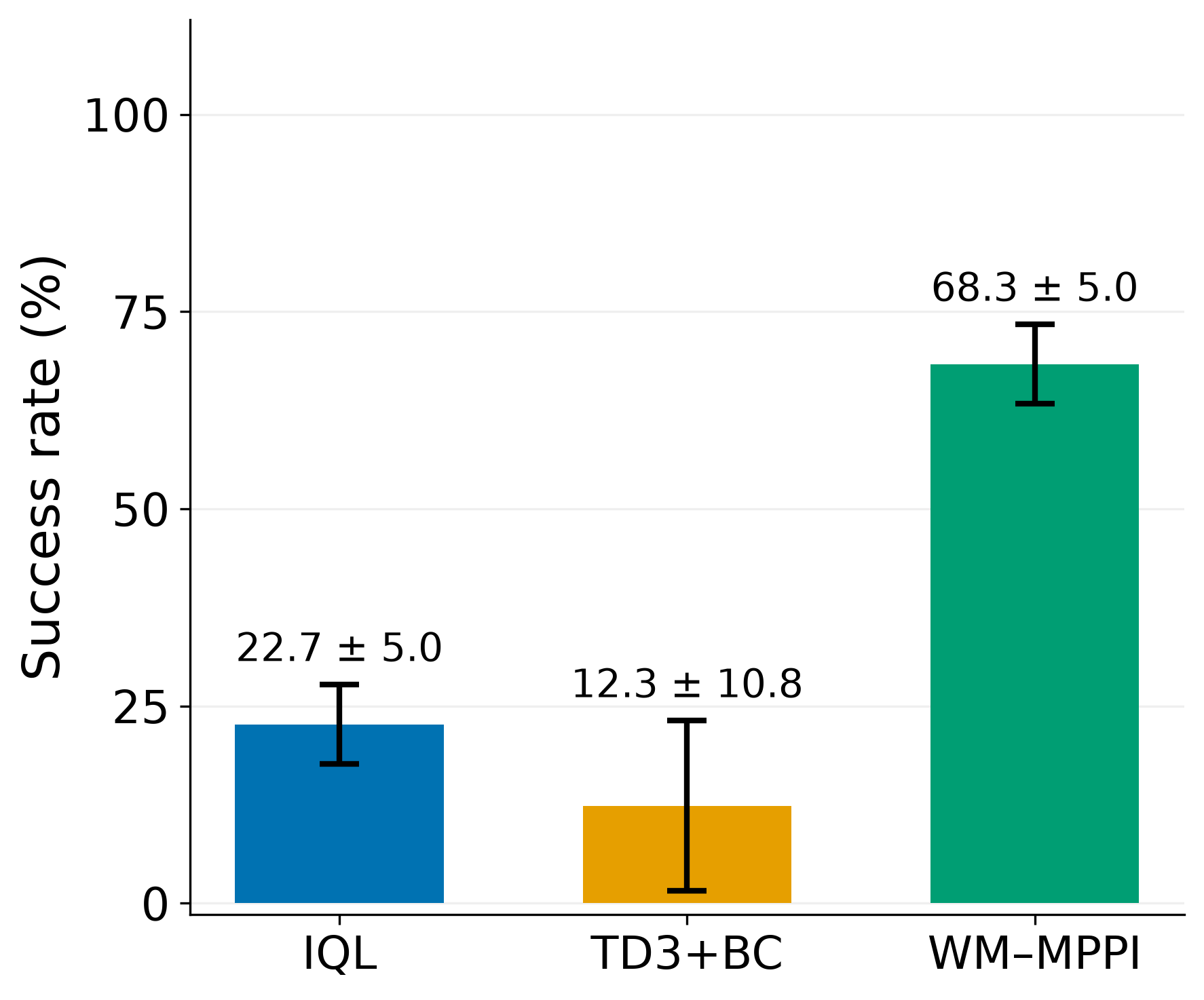} &
 \includegraphics[width=0.32\textwidth]{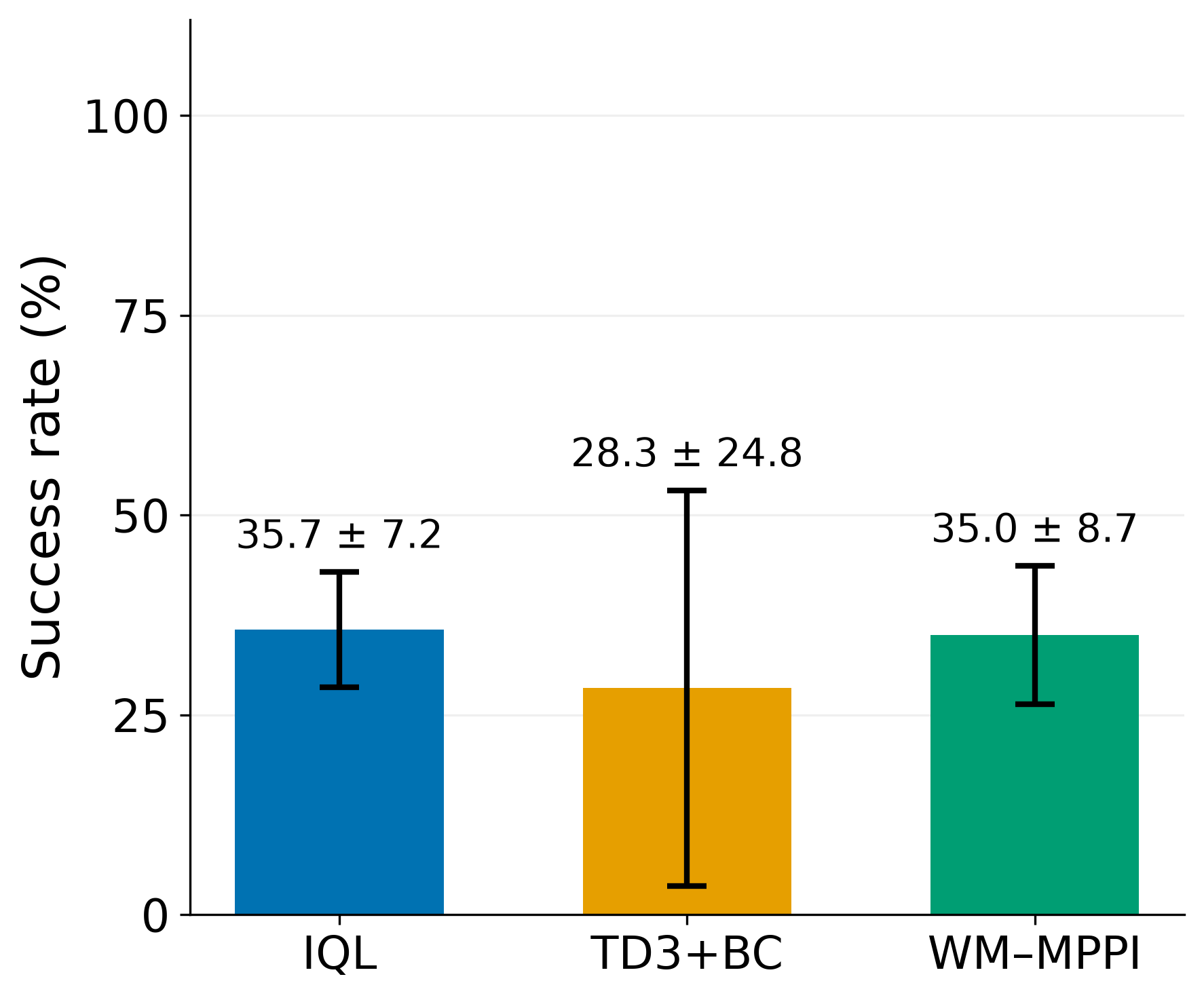} \\
 \footnotesize{(a) \texttt{Reach-Goal}} & \footnotesize{(b) \texttt{Reach-Goal-Clearance}} & \footnotesize{(c) \texttt{Push-Box}}
 \end{tabular}

 \caption{Success rates over 100 matched episode seeds per task for IQL~\cite{kostrikov2021iql}, TD3+BC\cite{fujimoto2021minimalist} and WM-MPPI (ours).}
 \label{fig:success-rates}
\end{figure*}

\begin{figure}[ht]
 \centering
 \includegraphics[width=0.7\linewidth]{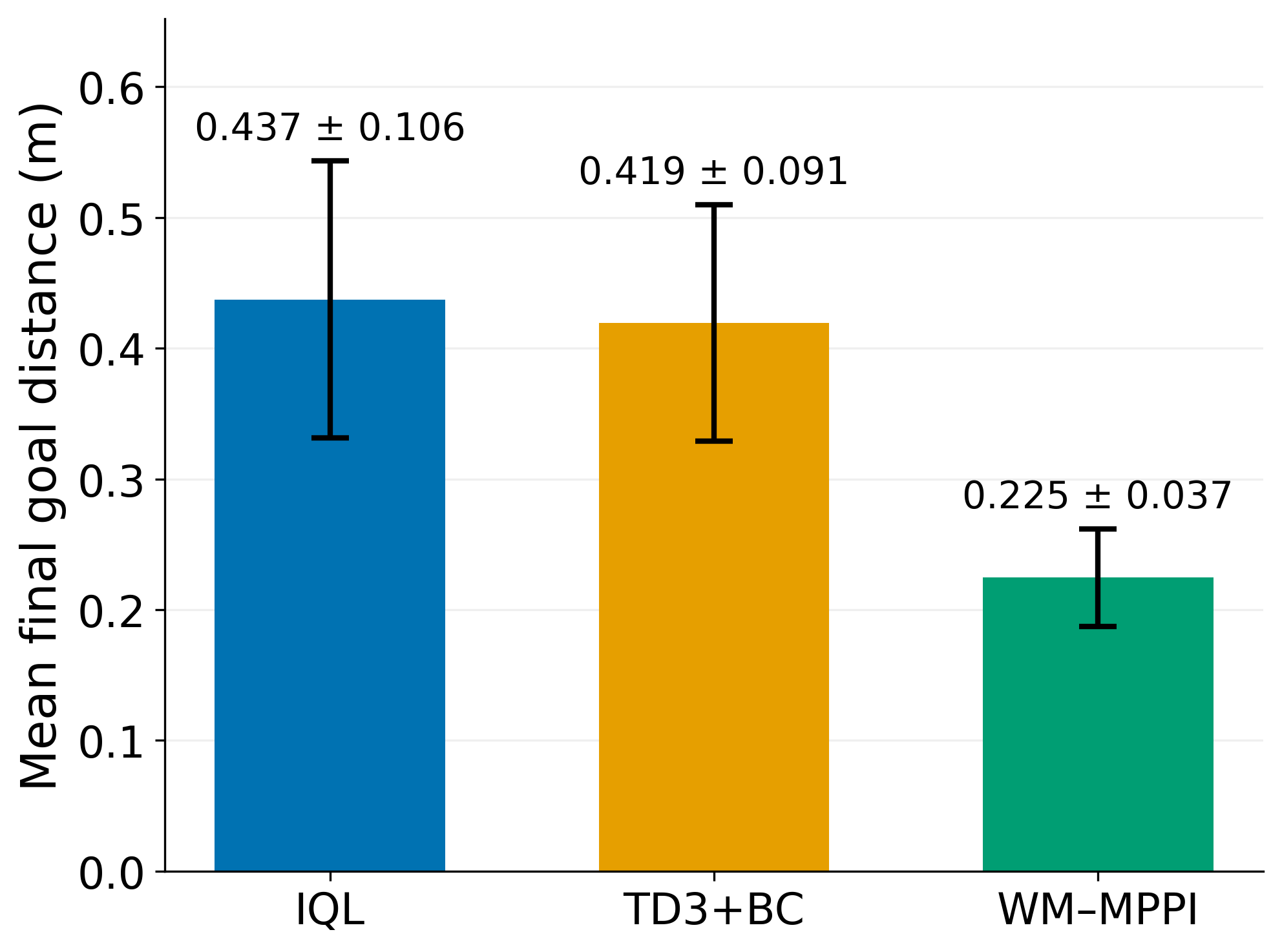}
 \caption{Mean final box distance for the \texttt{Push-Box} task.}
 \label{fig:ditance-push}
\end{figure}

\begin{figure*}[t]
 \centering
 \begin{tabular}{@{}c@{\hspace{0.02\linewidth}}c@{\hspace{0.02\linewidth}}c@{}}
  \includegraphics[width=0.32\linewidth]{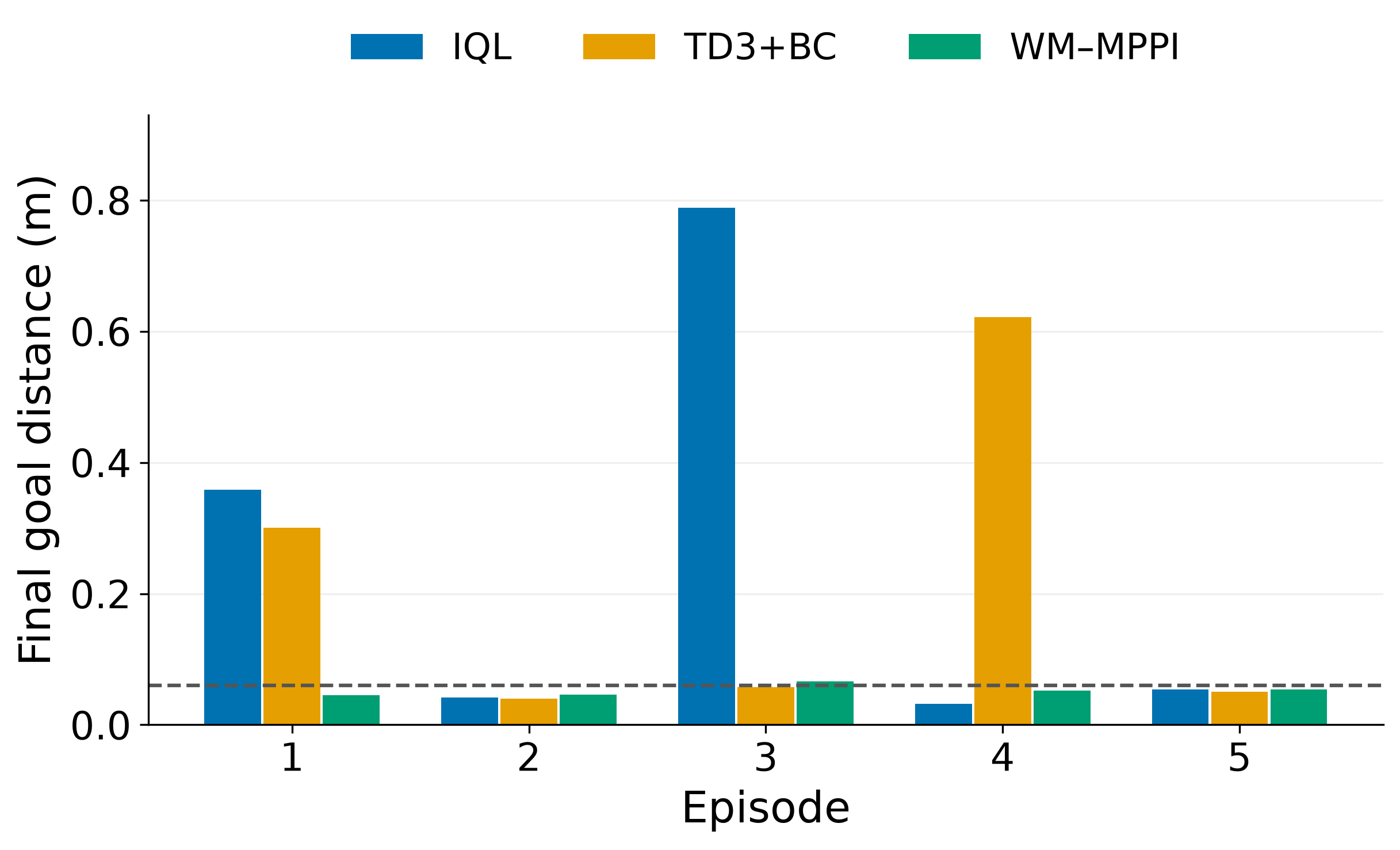} &
  \includegraphics[width=0.32\linewidth]{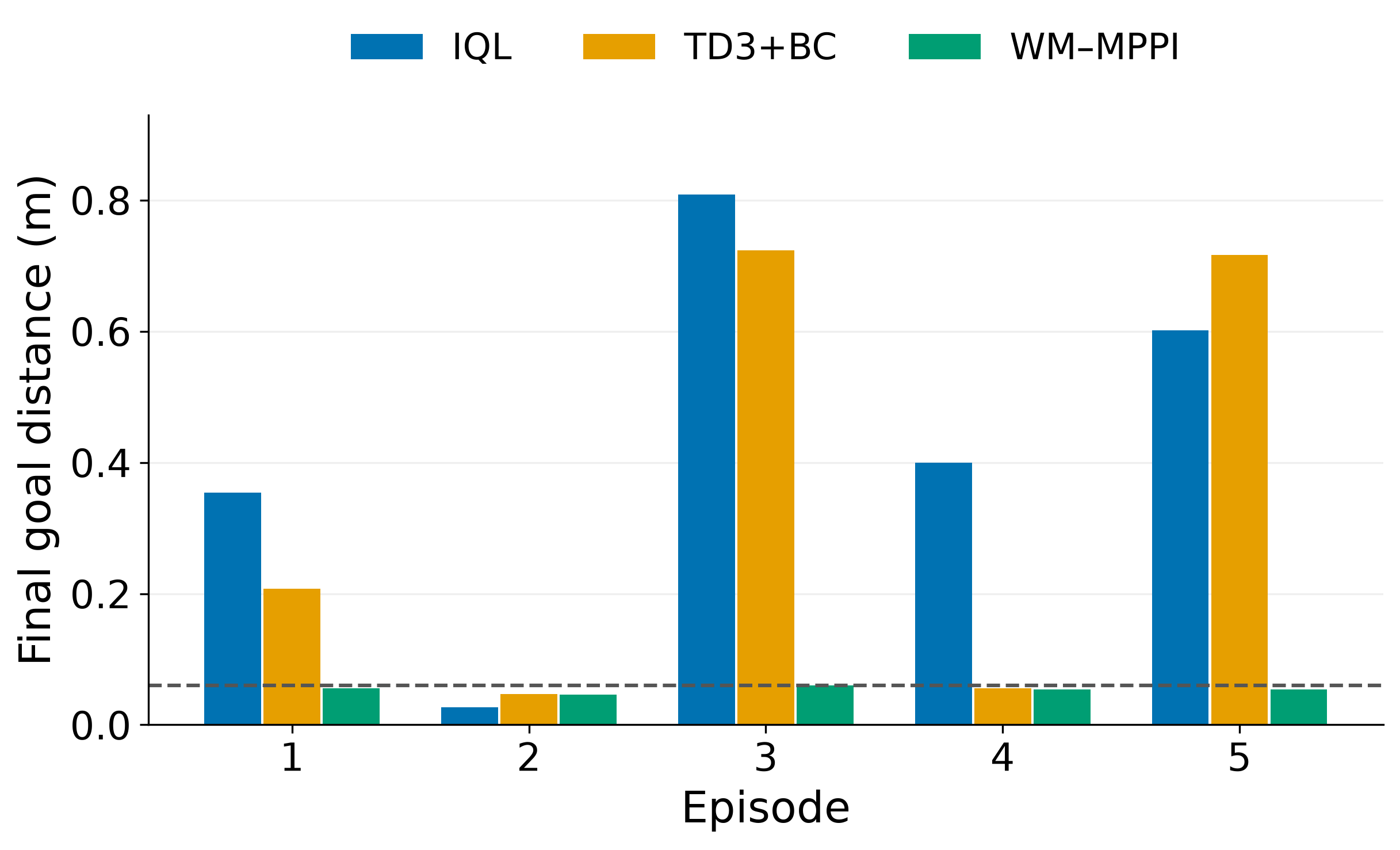} &
  \includegraphics[width=0.32\linewidth]{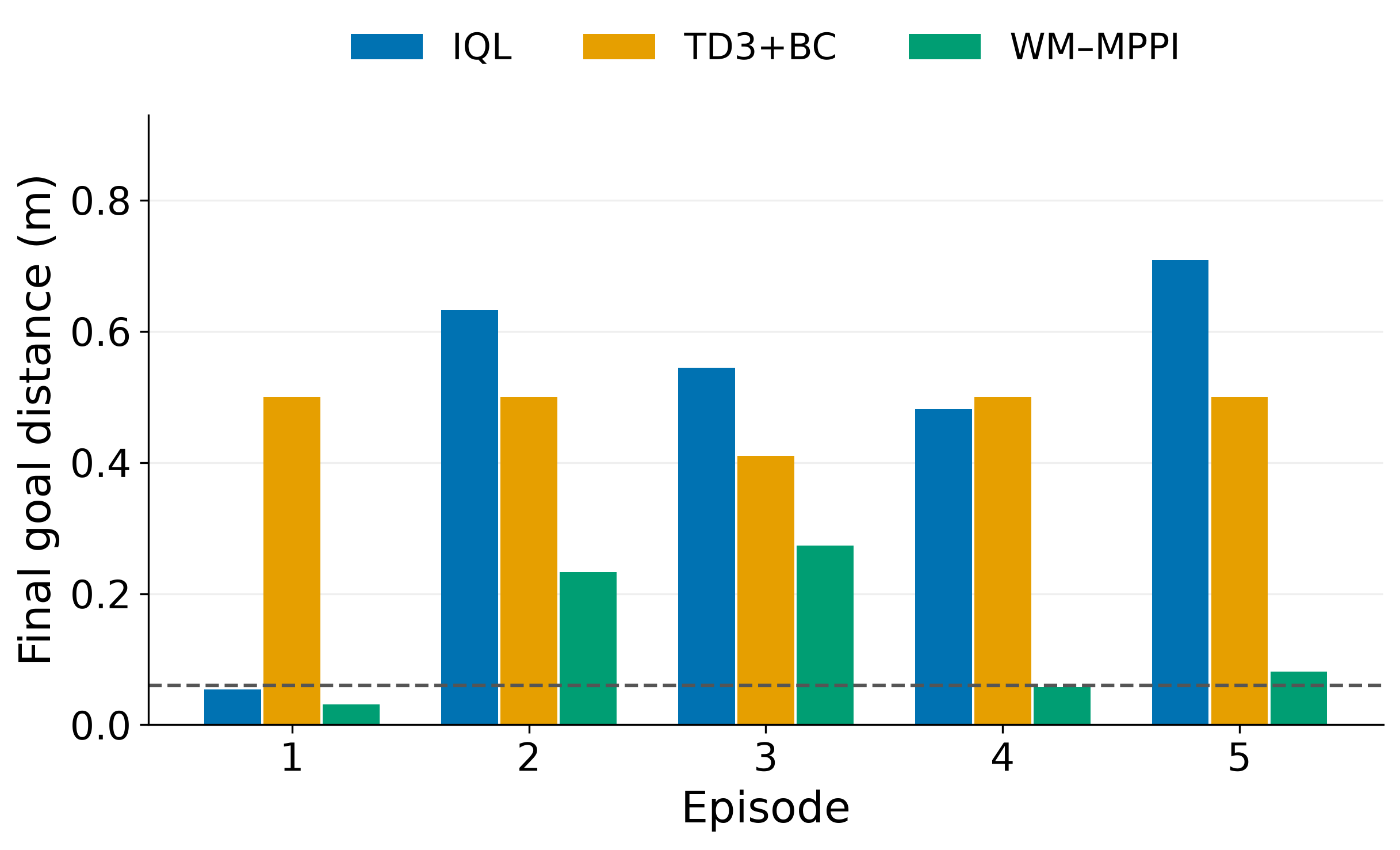}
  \\
 \footnotesize{(a) \texttt{Reach-Goal}} & \footnotesize{(b) \texttt{Reach-Goal-Clearance}} & \footnotesize{(c) \texttt{Push-Box}}
 \end{tabular}
 \caption{Final end-effector (a--b) and box (c) distance for the first five evaluation episodes.}
 \label{fig:distance-clearance}
\end{figure*}

We compare WM-MPPI, IQL, and TD3+BC on the three tasks defined in
Section~\ref{sec:tasks}, using the same 100 evaluation episode seeds for
each method within each task. We train each of the methods three times, with different network initializations, and evaluate each of them in the 100 scenarios. The goal tolerance is $0.06\,\mathrm m$.
Episodes terminate at success or timeout of 10 seconds, while in \texttt{Reach-Goal-Clearance},
a violation of the $0.05\,\mathrm m$ base-box margin also terminates the
episode as a failure. The evaluated WM-MPPI controller uses learned
rollouts only, without analytical collision rollouts or an execution
guard.

Figure~\ref{fig:success-rates} reports the
percentage of successful episodes, and the standard deviation regarding the different versions of the network. Across all figures, blue denotes IQL,
orange TD3+BC, and green WM-MPPI.

WM-MPPI achieves the highest observed success across the two tasks that involve reaching a goal with the end effector. Every method success rate is higher in \texttt{Reach-Goal} task, as it is the most similar to the task present during training. Offline baselines perform
similarly on the reaching tasks but diverge substantially on pushing,
where the success rate metric of TD3+BC presents a considerably higher standard deviation. This may happen because favor imitating common actions in the dataset over learning the coordinated contact sequence needed to push the box toward goals poorly covered by the demonstrations. Clearance reduces success for every method, as requires extra complexity. The success rate of WM-MPPI is slightly lower than IQL in \texttt{Push-Box} task. However, the mean final distance to the goal is almost half, as seen in Figure~\ref{fig:ditance-push}. This shows that, even though the distance threshold set is surpassed in a similar number of episodes, WM-MPPI has a better overall performance that gets the box closer to the goal.

Figure~\ref{fig:distance-clearance} shows the first
five evaluation episodes.
Distances are measured at episode termination, not at a common elapsed
time. The plots share a vertical scale in metres, and the dashed line
marks the $0.06\,\mathrm m$ tolerance. These examples illustrate individual
outcomes rather than summarize all 100 episodes. The reason why there are scenarios with very large error, is that action errors move the policy into poorly represented states, where further errors accumulate and drive the robot away from the goal instead of correcting its trajectory. This happens because the dataset does fully cover these tasks.

The comparison is consistent with an advantage of selecting actions
through an explicit task cost rather than a learned goal-conditioned
policy. Differences between hindsight training goals and evaluation
goals, or unfamiliar state-action combinations during execution, could
contribute to the baseline results.

More extensive task-specific reward engineering could improve the offline
DRL baselines, although this possibility is not evaluated here. Such
changes would generally require retraining or adapting these policies.
In contrast, our world model is trained independently of the downstream
task: a new objective can be specified through the MPPI cost at deployment
without retraining the dynamics model. The task therefore need not be
known during model training. This flexibility does not eliminate cost
design, but makes it interactive and does not require retraining.

The world model is also vulnerable to out-of-distribution states and
actions, even though it outperforms the baselines. During data collection, box motion arises incidentally during
reaching rather than from demonstrations of sustained, goal-directed
pushing. Consequently, the contact sequences required by
\texttt{Push-Box} may be poorly represented, making their effects harder
to predict over a rollout. 
Identifying out-of-distribution predictions, quantifying uncertainty,
and accounting for model errors during planning are therefore important
directions for further research.

\begin{figure}[t]
 \centering
 \includegraphics{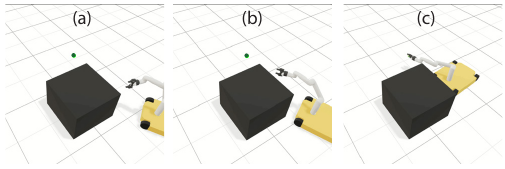}
 \caption{\texttt{Reach-Goal-Clearance}. The robot maneuvers around the box while maintaining base clearance,
 bringing its end effector to the green goal point.}
 \label{fig:qual-reach-1}
\end{figure}

\begin{figure}[t]
 \centering
 \includegraphics{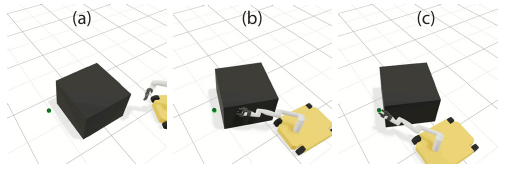}
 \caption{\texttt{Reach-Goal-Clearance}. The robot pushes the
 box aside with its end effector, creating space to reach the green goal
 point without violating base--box clearance.}
 \label{fig:qual-reach-2}
\end{figure}

\begin{figure}[t]
 \centering
 \includegraphics{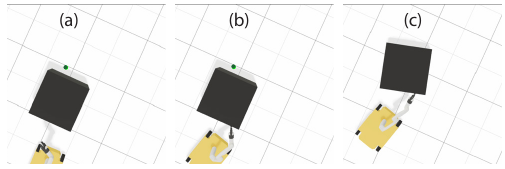}
 \caption{\texttt{Push-Box}. The end
 effector establishes contact and pushes the box until its center
 reaches the goal marked by the green point.}
 \label{fig:qual-push-1}
\end{figure}

\begin{figure}[t]
 \centering
 \includegraphics{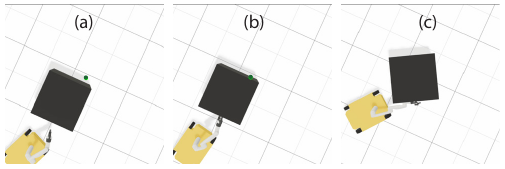}
 \caption{\texttt{Push-Box}. A second successful sequence in which end-effector contact moves the box
 center to the green goal point.}
 \label{fig:qual-push-2}
\end{figure}

Figures~\ref{fig:qual-reach-1}--\ref{fig:qual-push-2} illustrate four
successful WM-MPPI episodes, with snapshots ordered from left to right
and the goal marked by a green point. The reaching examples show two
ways to satisfy base clearance: maneuvering around the box or moving it
aside to reach the end-effector goal. Both behaviors naturally emerge from the fusion of the world model with the MPPI planner. The pushing examples instead use
end-effector contact to bring the box center to the goal.

\section{Conclusions}\label{sec:conclusions}
This work presented an offline-trained, history-conditioned world model that
combines latent dynamics prediction with a physical-state decoder and
MPPI control. Separating dynamics learning from task specification allows
the same model to support different objectives through planning costs,
without task-specific dynamics retraining. In simulated mobile
manipulation, WM-MPPI achieved the highest observed success across
reaching, reaching with clearance, and box pushing compared with IQL and
TD3+BC. Qualitative examples illustrate both obstacle avoidance and
purposeful object displacement, which are tasks that were not the ones used to gather the training data.

The main existing limitation is that performance depends on interaction-data
coverage and rollout accuracy. Future work will study
out-of-distribution detection, uncertainty-aware planning, and richer
contact data to mitigate model errors, alongside evaluation on physical robots.

\section*{Acknowledgments}
The authors used GPT-6 for language editing and writing enhancement. The authors retain full responsibility for the content of
this paper.

\bibliographystyle{IEEEtran}
\bibliography{IEEEabrv,references}

\end{document}